\documentclass{article}

\usepackage{multirow}
\usepackage{xcolor}
\usepackage{microtype}
\usepackage{graphicx}
\usepackage{subcaption}
\usepackage{booktabs} 
\usepackage{enumitem}
\newcommand{\Official}{\textsuperscript{\(\dagger\)}}

\usepackage{hyperref}

\usepackage[preprint]{icml2027}
\makeatletter
\def\ICML@preprint{}
\makeatother

\usepackage{amsmath}
\usepackage{amssymb}
\usepackage{mathtools}
\usepackage{amsthm}

\usepackage[capitalize,noabbrev]{cleveref}

\theoremstyle{plain}

\theoremstyle{definition}

\theoremstyle{remark}

\usepackage[textsize=tiny]{todonotes}

\icmltitlerunning{DStream: Parallel Speculative Decoding with Streaming Target Features}

\begin{document}

\twocolumn[
  \icmltitle{DStream: Parallel Speculative Decoding with Streaming Target Features}

  \icmlsetsymbol{equal}{*}

  \begin{icmlauthorlist}
  \icmlauthor{Jinwei Gan}{}
  \icmlauthor{Zhihao Chen}{}
  \icmlauthor{Yong Wang}{}
  \icmlauthor{Zifeng Cheng}{}
  \icmlauthor{Dunyao Xue}{}
  \icmlauthor{Zhiwei Jiang}{}
  \icmlauthor{Qing Gu}{}
  \icmlauthor{Xiangxiang Chu}{}
\end{icmlauthorlist}

  \icmlkeywords{Machine Learning, ICML}

  \vskip 0.3in
]
\makeatletter
\global\icml@noticeprintedtrue

\begingroup
\renewcommand{\@makefntext}[1]{\noindent#1}
\renewcommand{\thefootnote}{}
\footnotetext{%
\raggedright
AMAP, Alibaba Group, China.\\[2pt]
Nanjing University, Nanjing, China.}
\endgroup
\makeatother

\begin{abstract}
Parallel drafters accelerate speculative decoding by
predicting multiple tokens in one forward pass.
However, accuracy declines at later positions, and
early errors can block the acceptance of subsequent
correct tokens.
Iterative refinement can address both issues, but
each additional pass incurs latency.
We introduce DStream, a parallel speculative decoding
framework that exploits the progressive availability
of target hidden states to generate and refine drafts
during verification.
DStream first rescores the submitted block to anticipate
likely verification outcomes.
For each selected outcome, it generates an initial
continuation using intermediate target features and
revises its predictions as deeper features become
available.
This design allows multiple drafting passes to overlap
with a single target verification pass.
Across seven benchmarks, DStream achieves the highest
average decoding speedup among the evaluated methods
on both Qwen3-4B and Qwen3-8B under greedy decoding
and stochastic sampling.
At a matched block size of 32, DStream improves both
acceptance length and decoding speed over DFlash
in all 28 evaluation settings, achieving average
speedups over autoregressive decoding of up to
$5.56\times$ under greedy decoding and $4.14\times$
under stochastic sampling.
\end{abstract}

\section{Introduction}
\label{sec:ls-intro}

Speculative decoding accelerates autoregressive generation by
using a lightweight draft model to propose multiple tokens
that a larger target model verifies in a single forward
pass~\citep{leviathan2023fast,chen2023accelerating}.
Its efficiency depends on both the number of tokens accepted
per round and the latency of each round.
Recent methods improve drafting accuracy by conditioning
on target hidden states~\citep{li2024eagle,li2025eagle}.
Parallel drafters such as DFlash~\citep{chen2026dflash}
further reduce drafting latency by predicting an entire
block of tokens simultaneously.
However, parallel drafting faces two challenges in producing
long accepted prefixes.
First, predicting tokens farther into the block becomes
increasingly difficult without observing the intervening tokens.
Second, even correct predictions can be discarded because
verification stops accepting draft tokens at the first
mismatch~\citep{stern2018blockwise,li2025gumiho}.
Consider a block of 31 proposed tokens that differs from
the target's greedy continuation at exactly one position.
An error at the last position allows 30 tokens to be
accepted, whereas an error at the first position leaves
none accepted.

\begin{figure}[t]
    \centering
    \includegraphics[width=\columnwidth]
    {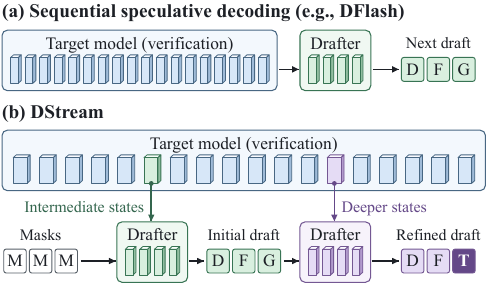}
    \caption{\textbf{Sequential speculative decoding
vs.\ DStream.}
(a) Drafting begins after target verification.
(b) DStream generates an initial draft using
intermediate target features and refines it with
deeper features during the same verification pass.
Both passes share the same drafter.}
    \label{fig:intro_models}
    \vspace{-6pt}
\end{figure}

Iterative refinement~\citep{lee2018deterministic,
ghazvininejad2019maskpredict} offers a way to address
both challenges.
By revisiting its predictions with the initial draft as
context, the drafter can improve accuracy throughout the
block and correct early errors that prevent later tokens
from being accepted.
We observe both effects when replaying 7{,}429 contexts
from AIME25 with Qwen3-8B, evaluating the initial and
refined drafts against the same greedy continuation.
Refinement improves accuracy at all 31 draft positions,
raising mean accuracy from 12.72\% to 17.75\% across
positions 16--31.
Moreover, among the 3{,}078 contexts in which refinement
extends the accepted prefix, \textbf{32.6\% of the
additional accepted tokens were already correct in the
initial draft}.
However, under a sequential schedule
(Figure~\ref{fig:intro_models}a), each additional
drafting pass increases decoding latency, even when
the accepted prefix remains unchanged.
This raises a natural question:
\emph{Can the drafter refine its predictions while the
target is still verifying the current block?}

Our key observation is that \textbf{target verification
provides both time for drafting and a stream of
progressively deeper features for refinement}.
During verification, the target model produces hidden
states layer by layer, well before the final verification
outcome is known.
Starting early leaves more time for drafting but limits
access to deeper target features, whereas waiting for
deeper features shortens the remaining verification window.
We address this trade-off with DStream, a parallel
speculative decoding framework that progressively refines
candidate drafts as target features become available.
As illustrated in Figure~\ref{fig:intro_models}b,
the drafter first generates an initial continuation
using intermediate target features.
As deeper features become available, the same drafter
takes its initial predictions as input and revises
them using these newly available features.
Causal attention ensures that the hidden states of any
retained prefix remain unaffected by subsequently rejected
tokens, allowing the drafter to exploit these features
throughout verification.

Starting early requires anticipating where the next
block will begin.
Following \citet{kumar2026ssd}, we prepare continuations
for a small set of likely verification outcomes, each
specified by an acceptance boundary and the next
\emph{anchor} token.
To select these branches before the first feature readout,
DStream uses the drafter itself to rescore the submitted
block during the early layers of target verification.
Access to the complete draft allows the drafter to
reassess individual predictions in context and rank
candidate boundary--anchor pairs.
For each selected branch, the drafter holds the anchor
fixed and predicts a suffix from masked positions.
When deeper features arrive, the same drafter replaces
the masks with its initial predictions and revises the
suffix using bidirectional context within the draft block.
All branches are processed in a single forward pass per
stage.
Once verification completes, we reuse the refined draft
if both the boundary and anchor match the realized outcome.
Otherwise, we generate a fresh draft in one pass from
the verified context.
Rescoring only guides branch selection, while verification
uses the original proposal probabilities to preserve the
standard speculative sampling rule.

We evaluate DStream on Qwen3-4B and Qwen3-8B~\citep{qwen3}
across seven benchmarks spanning mathematical reasoning,
code generation, and dialogue.
We measure single-sequence decoding speed with the target
and drafter deployed on separate NVIDIA H20 GPUs for
DStream.
At a block size of 32, DStream achieves longer acceptance
lengths and faster decoding than DFlash on every benchmark
for both target models under greedy decoding.
On Qwen3-8B, mean acceptance length increases from 6.48
to 7.57 tokens, and mean speedup over autoregressive
decoding increases from $4.60\times$ to $5.56\times$.
On Qwen3-4B, mean speedup increases from $4.11\times$
to $5.30\times$.
Under stochastic sampling ($T=1$), mean speedups
reach $4.00\times$ on Qwen3-4B and $4.14\times$
on Qwen3-8B.

Our contributions are threefold:
\begin{itemize}[leftmargin=*,itemsep=3pt,topsep=0pt,parsep=0pt]
    \item We introduce DStream, a parallel speculative
    decoding framework that exploits streaming target
    features to progressively refine candidate drafts.
    By drafting early and incorporating deeper features
    as they arrive, DStream overlaps both initial
    drafting and refinement with a single verification
    pass.

    \item We develop an early branch prediction strategy
    that uses the drafter itself to rescore the submitted
    block during the initial layers of verification,
    improving the selection of candidate acceptance
    boundaries and anchor tokens.

    \item We show that refinement extends accepted
    prefixes by improving predictions throughout the
    block and recovering already correct tokens beyond
    earlier errors. Across seven benchmarks, DStream
    achieves the highest average decoding speedup among
    the evaluated methods for both target models under
    greedy and stochastic decoding.
\end{itemize}

\section{Related Work}

\noindent\textbf{Speculative decoding.}
Efficient LLM inference has been widely studied from
multiple perspectives, including query-aware sparse
attention~\citep{tang2024quest,wang2026fasa} and
speculative decoding~\citep{xia2023specdec,
leviathan2023fast,chen2023accelerating}.
Speculative decoding accelerates autoregressive generation
by verifying multiple draft tokens in parallel.
Tree-based approaches further improve decoding efficiency
by exploring alternative
continuations~\citep{miao2024specinfer,chen2024sequoia}.
To improve drafting accuracy, EAGLE~\citep{li2024eagle}
leverages target hidden states for autoregressive feature
prediction. Subsequent work introduces dynamic draft
trees~\citep{DBLP:conf/emnlp/LiW0024} and multi-layer
feature fusion~\citep{li2025eagle}.
However, autoregressive drafting still incurs sequential
computational overhead.

\noindent\textbf{Parallel draft generation.}
Parallel drafting reduces generation latency by predicting
multiple future tokens simultaneously.
Early approaches employ multiple decoding
heads~\citep{DBLP:conf/icml/CaiLGPLCD24,
DBLP:journals/corr/abs-2402-05109}.
Recent advances in diffusion language models have explored
cross-block decoding~\citep{zou2026ahd} and preference
alignment through knowledge transfer from autoregressive
models~\citep{lin2026armap}.
In speculative decoding, parallel prediction is enabled
through model adaptation~\citep{an2026pard} and block
diffusion~\citep{chen2026dflash}.
BlockPilot~\citep{zhang2026blockpilot} further adapts
the draft block size to individual inputs using prefill
representations.
To better capture intra-block dependencies, recent
approaches incorporate lightweight sequential
modules~\citep{DBLP:journals/corr/abs-2607-05147,
DBLP:journals/corr/abs-2610-23787},
inject predecessor features across
layers~\citep{zhang2026dspine}, or refine draft
predictions in parallel~\citep{wang2026xpress}.
Other approaches improve draft quality through iterative
editing~\citep{DBLP:journals/corr/abs-2609-38510}
or uncertainty-guided
reconsideration~\citep{le2026reconsideration}.
Nevertheless, additional refinement steps introduce
a trade-off between acceptance length and drafting latency.

\noindent\textbf{Parallel speculative decoding.}
Parallel speculative decoding seeks to overlap draft
generation and target verification.
PEARL~\citep{DBLP:conf/iclr/LiuLLLZHS25} introduces
pre-verification and post-verification to reduce mutual
waiting between the two models.
SSD~\citep{kumar2026ssd} anticipates potential verification
outcomes and precomputes corresponding drafts for the
next decoding round.
Concurrent work, including DPara~\citep{liu2026dpara},
JetSpec++~\citep{feng2026jetspec}, and
PaPaSpec~\citep{hersche2026papaspec}, also explores
overlapping parallel draft generation with target
verification.
DStream exploits progressively available target hidden
states to iteratively refine candidate drafts during
verification. It also rescores the submitted draft early in
verification to improve branch selection and
reduce fallback overhead.

\section{Preliminaries}
\label{sec:preliminaries}

\noindent\textbf{Speculative decoding.}
Let $p_\theta$ and $q_\phi$ denote the target and draft
models, respectively.
At the beginning of each decoding round, the target model
has processed a prefix $c$ and generated an additional
token $a$, referred to as the \emph{anchor}.
Given $(c,a)$, a parallel drafter proposes $m$ tokens
$y_{1:m}$ in a single forward pass~\citep{chen2026dflash}.
We denote the proposal distribution at position $i$ by
$q_i$ and the verification block size by $B=m+1$,
including the anchor.
The target model processes $(a,y_{1:m})$ in parallel
to obtain the next-token distributions
\begin{equation}
    p_i(v)=p_\theta(v\mid c,a,y_{<i}),
    \quad 1\leq i\leq m+1.
    \label{eq:target-distribution}
\end{equation}

Under greedy decoding, the verifier accepts consecutive
draft tokens that match the target model's predictions.
Under speculative sampling~\citep{leviathan2023fast,
chen2023accelerating}, each draft token $y_i$ is accepted
with probability
\begin{equation}
    \alpha_i=\min\left\{
        1,\frac{p_i(y_i)}{q_i(y_i)}
    \right\}.
    \label{eq:acceptance}
\end{equation}
At the first rejection, the verifier produces a replacement
token using the target's greedy prediction or sampling
from the normalized positive part of $p_i-q_i$,
depending on the decoding strategy.
If all draft tokens are accepted, an additional token
is generated from $p_{m+1}$.
Let $K$ denote the number of accepted draft tokens and
$b$ the replacement or bonus token.
Each round emits $K+1$ tokens, defining the acceptance
length $\mathrm{AL}=K+1$ and its mean
$\tau=\mathbb{E}[\mathrm{AL}]$.
The next round starts with the updated prefix and anchor
\begin{equation}
    c'=(c,a,y_{1:K}),\qquad a'=b.
    \label{eq:next-context}
\end{equation}

\noindent\textbf{Parallel speculative decoding.}
In standard speculative decoding, the drafter must wait
for verification to determine $(K,b)$ before generating
the next block, placing drafting on the critical path.
SSD~\citep{kumar2026ssd} overlaps drafting and verification
by anticipating possible verification outcomes.
Each candidate outcome is represented by a \emph{branch}
$(k,z)$, where $k$ denotes a predicted acceptance boundary
and $z$ a predicted next anchor.
While the target verifies the current block, the drafter
prepares a continuation for each selected branch.
A \emph{branch hit} occurs when the selected branches
include the realized outcome $(K,b)$, allowing the
corresponding continuation to be reused.
Otherwise, a \emph{branch miss} requires generating a
fresh continuation from the verified context.

\section{Methodology}
\label{sec:methodology}

\begin{figure*}[t]
    \centering
    \includegraphics[width=\textwidth]{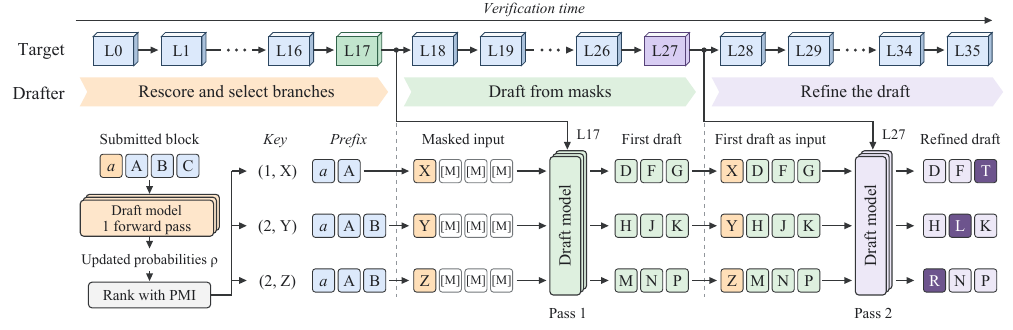}
    \caption{
    \textbf{Overview of DStream.}
    While the target verifies the current block, the
    drafter rescores the submitted draft to predict
    likely acceptance boundaries and next anchors.
    At layer 17, the drafter generates an initial
    continuation for each selected branch using
    intermediate target features and masked inputs.
    At layer 27, it incorporates deeper target features
    and revises its initial predictions.
    All branches are processed in parallel at each stage.
    Dark purple denotes tokens changed during refinement.
    }
    \label{fig:method}
    \vspace{-8pt}
\end{figure*}

\subsection{Overview}
\label{sec:overview}

DStream exploits the progressive availability of target
hidden states to generate and refine the next draft
during verification of the current block.
As illustrated in Figure~\ref{fig:method}, the drafter
first rescores the submitted draft during the early
layers of target verification to anticipate likely
acceptance boundaries and next anchors.
For each selected boundary--anchor pair, it generates
an initial continuation as soon as intermediate target
features become available and subsequently revises
its predictions using deeper features from the same
verification pass.
This schedule allows drafting to begin early while
still benefiting from representations computed later
in verification.
Once the verification outcome is known, DStream reuses
the matching refined draft or generates a fresh draft
in a single masked forward pass.

\subsection{Streaming Draft Refinement}
\label{sec:streaming}

\noindent\textbf{Causal feature reuse.}
Although the acceptance boundary remains unknown during
verification, causal attention ensures that the hidden
states of any retained prefix are unaffected by
subsequent tokens~\citep{vaswani2017attention}.
The target representations of a candidate prefix
can therefore be used before verification completes.
For each candidate branch $(k,z)$, the drafter
conditions on the target representations of
$(c,a,y_{1:k})$ and treats $z$ as the next anchor.
As verification progresses, the drafter receives
increasingly deep representations of the same prefix,
allowing it to refine an existing continuation without
waiting for the final verification outcome.

\noindent\textbf{Incremental feature fusion.}
Let $\mathcal{J}$ denote the set of target layers
from which we extract hidden states, and let $X_j$
denote the hidden states of the current verification
block at layer $j$.
We project the hidden states of each selected layer
into a common space and accumulate their contributions.
At readout layer $\ell$, the fused representation is
obtained using RMSNorm~\citep{zhang2019rmsnorm} as
\begin{equation}
    \begin{aligned}
        A_\ell
        &=\sum_{\substack{j\in\mathcal{J}\\j\leq\ell}}
        X_jW_j,\\
        F_\ell
        &=\operatorname{RMSNorm}_{\ell}(A_\ell),
    \end{aligned}
    \label{eq:feature-fusion}
\end{equation}
where $W_j$ is a learnable projection matrix.
We retain the unnormalized sum $A_E$ at the early
readout layer $E$ and update it incrementally as
additional target features become available.
At the later readout layer $L>E$, we obtain
\begin{equation}
    A_L=A_E+
    \sum_{\substack{j\in\mathcal{J}\\E<j\leq L}}
    X_jW_j.
    \label{eq:incremental-fusion}
\end{equation}
Each layer contributes only once, and the resulting
features are shared across candidate branches.
Since the target has already processed the historical
prefix $c$, we use its fused representation from
a deeper readout layer $H\geq L$.
Writing $F_\ell(u)$ for the fused features of a
token sequence $u$, we construct the conditioning
context for each branch as
\begin{equation}
    C_\ell(k)=
    \left(F_H(c),F_\ell(a,y_{1:k})\right).
    \label{eq:branch-context}
\end{equation}
All branches and drafting passes share the historical
KV cache, and only the recent span receives updated
features between passes.
After verification, we append the retained span
$(a,y_{1:K})$ to the cache using its layer-$H$
representation.

\noindent\textbf{Draft generation and refinement.}
Let $D_\phi(C,z,g)$ denote the shared drafter
parameterized by $\phi$, which predicts a token
distribution at each draft position given a
conditioning context $C$, an anchor $z$, and
a sequence of draft inputs $g$.
When layer-$E$ features become available, the drafter
predicts all $m$ draft positions in parallel from
masked inputs,
\begin{equation}
    \begin{aligned}
        Q^{(1)}
        &=D_\phi(C_E(k),z,\mathtt{[MASK]}^m),\\
        \hat{y}_i^{(1)}
        &=\arg\max_{v\in\mathcal{V}} Q_i^{(1)}(v).
    \end{aligned}
    \label{eq:first-pass}
\end{equation}
While the drafter generates this initial continuation,
the target continues computing deeper representations
of the same candidate prefix.
Once both the initial predictions and layer-$L$
features are available, we replace the masks with
the predicted tokens and update the conditioning
context while keeping the anchor fixed,
\begin{equation}
    Q^{(2)}
    =D_\phi(C_L(k),z,\hat{y}_{1:m}^{(1)}).
    \label{eq:second-pass}
\end{equation}
The second pass combines two complementary sources
of information.
Deeper target features provide a richer representation
of the prefix, while bidirectional attention within
the draft allows each position to incorporate tentative
predictions on both sides.
This enables the drafter to improve predictions
throughout the block and correct earlier errors that
would otherwise prevent subsequent correct tokens
from being accepted.
For example, the branch $(2,\mathtt{Y})$ in
Figure~\ref{fig:method} initially predicts
$(\mathtt{H},\mathtt{J},\mathtt{K})$.
Correcting $\mathtt{J}$ to $\mathtt{L}$ also makes
the subsequent correct prediction $\mathtt{K}$
eligible for acceptance.
Both passes share the same model parameters.
We obtain the final draft by taking the position-wise
argmax under greedy decoding or independently sampling
each position from $Q^{(2)}$ under speculative sampling.

\noindent\textbf{Parallel execution.}
We batch all selected branches into a single forward
pass at each stage, using a branch-specific attention
mask to prevent information exchange across candidate
continuations.
Let $t_s$ denote the time at which the target features
required by drafting pass $s$ become available,
$d_s$ its execution time, and $f_0$ the completion
time of branch selection.
All times are measured from the start of verification.
Since each pass requires both its target features
and the preceding computation to be complete,
its earliest completion time is
\begin{equation}
    f_s=\max\{t_s,f_{s-1}\}+d_s.
    \label{eq:streaming-schedule}
\end{equation}
For $S$ drafting passes and a verification latency
of $T_{\mathrm{v}}$, the time spent waiting for
candidate drafts after verification is
\begin{equation}
    T_{\mathrm{wait}}=
    \max\{0,f_S-T_{\mathrm{v}}\}.
    \label{eq:exposed-latency}
\end{equation}
DStream uses $S=2$ passes with readouts at layers
$E$ and $L$. If $f_1 \leq t_2$, refinement can
start at $t_2$. If $f_2 \leq T_v$, both passes
finish within verification. A branch miss still
incurs a fallback cost.

\subsection{Branch Selection via Draft Rescoring}
\label{sec:branch-selection}

\noindent\textbf{Rescoring the submitted draft.}
To prepare useful continuations before the first
feature readout, DStream must anticipate both the
acceptance boundary and the next anchor under a
branch budget $R$.
The original proposal distributions $q_{1:m}$
provide an initial estimate of token confidence.
Once the draft has been generated, however, the
complete sequence offers additional evidence about
the consistency of individual predictions.
We exploit this information by feeding the submitted
tokens back into the same drafter.
Let $C$ denote the conditioning context used to
generate the current draft.
The updated token distributions are
\begin{equation}
    \rho_{1:m}=D_\phi(C,a,y_{1:m}).
    \label{eq:rescoring}
\end{equation}
Each position can now be reassessed using the
surrounding predictions, helping identify potential
rejection positions and alternative anchors.
Since this computation requires only the existing
context and submitted tokens, it can proceed during
the early layers of target verification.
We perform rescoring after both branch hits and
misses and use the original proposal distributions
at initialization.

\noindent\textbf{Joint boundary and anchor prediction.}
Under an independence approximation across draft
positions, we score the outcome of retaining the
first $k$ submitted tokens and replacing the next
token with $z$ as
\begin{equation}
    \widehat{\pi}(k,z)=
    \left(\prod_{i=1}^{k}\rho_i(y_i)\right)
    \rho_{k+1}(z),
    \label{eq:joint-probability}
\end{equation}
where $0\leq k<m$ and $z\neq y_{k+1}$.
The product measures confidence in the retained
prefix, while the final term measures confidence
in the alternative anchor.
We use $\widehat{\pi}$ as a ranking proxy under
both greedy decoding and speculative sampling.
To favor anchors that are particularly likely in
the local context, we optionally incorporate
pointwise mutual information
(PMI)~\citep{church1990word},
\begin{equation}
    s(k,z)=\log\widehat{\pi}(k,z)+\lambda I(k,z),
    \label{eq:branch-score}
\end{equation}
where $I(k,z)$ measures the association between $z$
and the last two tokens of $(c,a,y_{1:k})$,
and $\lambda$ controls its contribution.
For each boundary, we retain the $M$ most likely
alternative anchors and select the $R$ highest-scoring
pairs across all boundaries.
Multiple branches can therefore share the same
boundary when several alternative anchors are
plausible.

\noindent\textbf{Branch resolution.}
Let $\mathcal{E}$ denote the set of selected
boundary--anchor pairs.
Once verification returns $(K,b)$, DStream reuses
the corresponding refined draft if
$(K,b)\in\mathcal{E}$.
Otherwise, it generates a fresh draft from the
verified context in a single masked forward pass,
\begin{equation}
    Q^{\mathrm{fb}}=
    D_\phi(C_L(K),b,\mathtt{[MASK]}^m).
    \label{eq:fallback}
\end{equation}
Full acceptance ($K=m$) follows the same fallback
procedure because the selected branches cover
replacement outcomes.
Rescoring affects only which continuations are
prepared in advance.
Verification always uses the original proposal
distributions $q_{1:m}$ that generated the submitted
tokens, preserving the standard speculative sampling
rule.

\subsection{Training}
\label{sec:training}

\noindent\textbf{Simulating feature availability.}
We train a shared drafter for both generation and
refinement while keeping the target model frozen.
To align training with inference, we reproduce the
progressive availability of target features across
the two drafting passes.
During inference, the historical prefix uses
layer-$H$ features, while the recent span consists
of the previous anchor and $K$ accepted draft tokens,
giving a variable length of $K+1\in[1,B]$.
Given a teacher-forced sequence
$x=(x_1,\ldots,x_n)$ and a sampled anchor $x_j$
with $j>1$, we simulate this variability by sampling
the recent span length as
\begin{equation}
    d_j\sim\operatorname{Unif}
    \{1,\ldots,\min(j-1,B)\}.
    \label{eq:span-sampling}
\end{equation}
For a drafting pass at readout layer $\ell$, the
representation of each context position $t<j$ is
\begin{equation}
    Z_{j,t}^{(\ell)}=
    \begin{cases}
        F_H[t], & t<j-d_j,\\
        F_\ell[t], & j-d_j\leq t<j,
    \end{cases}
    \label{eq:training-context}
\end{equation}
where $F_\ell[t]$ denotes the fused target features
at position $t$ and readout layer $\ell$.
Both passes share the same historical prefix,
recent span, and anchor.
Only the feature depth of the recent span changes
from $E$ to $L$.
The drafter receives no target features at or beyond
the anchor position.

\noindent\textbf{Refinement with predicted tokens.}
We construct the refinement inputs directly from
the first-pass predictions to expose the drafter
to its own errors during training.
The first pass predicts all draft positions from
masked inputs using layer-$E$ features.
Its position-wise argmax predictions then serve as
inputs to the second pass, together with the updated
layer-$L$ features.
We stop gradients through these discrete predictions
and supervise both passes directly.
This procedure trains the same drafter to generate
a continuation from masked inputs and revise it
as deeper target features become available.

\noindent\textbf{Training objective.}
Following prior work on knowledge distillation for
speculative decoding~\citep{zhou2024distillspec},
we train the drafter to approximate the frozen
target distributions.
Let $P_{j,i}$ denote the target distribution at
the $i$-th position following anchor $x_j$, and
let $Q_{j,i}^{(s)}$ denote the corresponding
draft distribution at pass $s$.
We combine forward KL divergence with $\ell_1$
distance, the latter being twice the total variation
distance, which is closely related to speculative
acceptance~\citep{sharma2026tvp}.
The per-position loss is
\begin{equation}
    \mathcal{D}(P,Q)=
    \beta D_{\mathrm{KL}}(P\|Q)
    +(1-\beta)\|P-Q\|_1,
    \label{eq:distillation}
\end{equation}
where $\beta\in[0,1]$ balances the two terms.
Since an early rejection prevents subsequent draft
tokens from being accepted, prediction errors at
earlier positions can have a greater impact on
acceptance length.
Recent work derives position-dependent training
weights from acceptance probabilities
~\citep{wu2026dpace,wu2026dpal}.
We adopt a fixed exponential decay across draft
positions and assign equal weight to both passes.
The overall objective is
\begin{equation}
    \mathcal{L}(\phi)=
    \frac{
        \sum_{j,i}w_{j,i}
        \sum_{s=1}^{S}
        \mathcal{D}(P_{j,i},Q_{j,i}^{(s)})
    }{
        \sum_{j,i}w_{j,i}
    },
    \label{eq:training-loss}
\end{equation}
where $w_{j,i}=\exp(-(i-1)/\gamma)$ for valid response
tokens and zero otherwise. Here, $\gamma>0$ controls
the decay rate.
\section{Experiments}

\subsection{Experimental Setup}
\label{sec:experimental-setup}

\noindent\textbf{Models and benchmarks.}
We evaluate DStream on Qwen3-4B and
Qwen3-8B~\citep{qwen3} across seven benchmarks
spanning three domains.
For mathematical reasoning, we use
GSM8K~\citep{gsm8k},
MATH-500~\citep{mathdataset,math500},
and AIME25~\citep{aime25}.
For code generation, we use
HumanEval~\citep{humaneval},
MBPP~\citep{mbpp}, and
LiveCodeBench~\citep{livecodebench}.
We use MT-Bench~\citep{mtbench} for multi-turn
dialogue.

\noindent\textbf{Training data.}
We train a separate drafter for each target model
using 800K prompt--response pairs from
OpenPerfectBlend~\citep{labonne2024openperfectblend},
with responses regenerated by the corresponding
target model in non-thinking mode.
For ablations requiring retraining, we train all
variants on the same subset of 80K examples.

\noindent\textbf{Baselines.}
We compare DStream with
EAGLE-3~\citep{li2025eagle},
SSD-E3~\citep{kumar2026ssd}, which uses EAGLE-3
as its drafter, and three parallel drafting methods,
DFlash~\citep{chen2026dflash},
Domino~\citep{huang2026domino}, and
DFlare~\citep{zhang2026dflare}.
We use a tree size of 60 for EAGLE-3 and a
branch budget of 32 for SSD-E3.
We evaluate DFlash at block sizes of 16 and 32,
Domino and DFlare at 16, and DStream at 32.

\noindent\textbf{Evaluation protocol.}
We evaluate single-sequence decoding under greedy
decoding ($T=0$) and stochastic sampling ($T=1$).
We report decoding speedup relative to standard
autoregressive decoding and mean acceptance length
($\tau$), defined as the average number of tokens
emitted per decoding round, including the bonus
token.
We compute the overall results as unweighted
arithmetic means across the seven benchmarks.
All main experiments use NVIDIA H20 GPUs with
BF16 precision.
For DStream, we place the target model and the
drafter on separate GPUs to overlap verification
and drafting.

\subsection{Main Results}

\noindent\textbf{Overall decoding performance.}
As shown in Table~\ref{tab:qwen3-decoding}, DStream
achieves the highest average speedup across all four
combinations of target model and decoding temperature,
outperforming the strongest baseline, DFlare, by
7.7\%--16.1\%.
Across the 28 individual evaluation settings, DStream
achieves the highest or tied-highest speedup in 25 cases.
Its advantage persists when controlling for block size.
At a block size of 32, DStream improves both acceptance
length and decoding speed over DFlash in all 28 settings,
with relative gains of 15.6\%--16.9\% in mean acceptance
length and 17.9\%--29.0\% in mean speedup.
These results indicate that DStream makes more effective
use of the available draft positions across different
model scales, task domains, and decoding regimes.

\noindent\textbf{Acceptance length and decoding speed.}
Longer accepted prefixes do not necessarily translate
into faster decoding~\citep{long2026dcore}.
Under greedy decoding with Qwen3-8B, increasing
the block size of DFlash from 16 to 32 raises
mean acceptance length from 6.27 to 6.48 but
reduces speedup from $4.68\times$ to $4.60\times$.
DStream mitigates this trade-off by overlapping
draft refinement with target verification.
On Qwen3-4B under greedy decoding, DStream achieves
a 7.7\% higher mean speedup than DFlare despite
nearly identical acceptance lengths (7.19 vs.\ 7.20).

\begin{table*}[t]
\centering
\caption{Decoding speedup over autoregressive decoding and
mean acceptance length \(\tau\) across seven benchmarks
with Qwen3-4B and Qwen3-8B under greedy (\(T=0\)) and
stochastic (\(T=1\)) decoding.
Numbers in parentheses indicate the tree size for EAGLE-3,
the branch budget for SSD-E3, and the block size for
DFlash, Domino, DFlare, and our method.
\Official{} denotes officially released draft checkpoints.
Avg.\ reports the unweighted arithmetic mean across
the seven benchmarks.
The best and second-best results are highlighted in
\textbf{bold} and \underline{underline}, respectively.}
\label{tab:qwen3-decoding}

\small
\setlength{\tabcolsep}{3pt}
\renewcommand{\arraystretch}{1.08}

\newcommand{\DraftSize}[1]{\textcolor{gray}{(#1)}}
\newcommand{\Speed}[1]{#1\(\times\)}
\newcommand{\BestSpeed}[1]{\textbf{#1}\(\boldsymbol{\times}\)}
\newcommand{\SecondSpeed}[1]{\underline{#1\(\times\)}}

\newcommand{\ResultPair}[2]{\Speed{#1} & #2}
\newcommand{\BestPair}[2]{\BestSpeed{#1} & \textbf{#2}}
\newcommand{\SecondPair}[2]{\SecondSpeed{#1} & \underline{#2}}

\newcommand{\BestS}[2]{\BestSpeed{#1} & #2}
\newcommand{\SecondS}[2]{\SecondSpeed{#1} & #2}

\newcommand{\BestA}[2]{\Speed{#1} & \textbf{#2}}
\newcommand{\SecondA}[2]{\Speed{#1} & \underline{#2}}

\newcommand{\BestSecond}[2]{\BestSpeed{#1} & \underline{#2}}
\newcommand{\SecondBest}[2]{\SecondSpeed{#1} & \textbf{#2}}

\newcommand{\MetricNames}{Speedup & \(\tau\)}
\newcommand{\TempRow}[1]{%
    \multicolumn{2}{c}{Temperature \(= #1\)}
    & \MetricNames & \MetricNames & \MetricNames
    & \MetricNames & \MetricNames & \MetricNames
    & \MetricNames & \MetricNames \\
}

\resizebox{\textwidth}{!}{%
\begin{tabular}{@{}ll*{8}{cc}@{}}
\toprule
\multirow{2}{*}{Model} & \multirow{2}{*}{Method}
& \multicolumn{6}{c}{\textsc{Math}}
& \multicolumn{6}{c}{\textsc{Code}}
& \multicolumn{2}{c}{\textsc{Chat}}
& \multicolumn{2}{c}{\textsc{Overall}} \\
\cmidrule(lr){3-8}
\cmidrule(lr){9-14}
\cmidrule(lr){15-16}
\cmidrule(lr){17-18}
& & \multicolumn{2}{c}{GSM8K}
  & \multicolumn{2}{c}{MATH-500}
  & \multicolumn{2}{c}{AIME25}
  & \multicolumn{2}{c}{HumanEval}
  & \multicolumn{2}{c}{MBPP}
  & \multicolumn{2}{c}{LCB}
  & \multicolumn{2}{c}{MT-Bench}
  & \multicolumn{2}{c}{\textit{Avg.}} \\
\midrule
\TempRow{0}
\midrule


\multirow{7}{*}{Qwen3-4B}
& EAGLE-3\Official{} \DraftSize{60}
& \ResultPair{2.01}{3.80}
& \ResultPair{1.89}{3.54}
& \ResultPair{1.88}{3.56}
& \ResultPair{1.86}{3.49}
& \ResultPair{1.88}{3.44}
& \ResultPair{1.84}{3.48}
& \ResultPair{1.88}{3.48}
& \ResultPair{1.89}{3.54} \\

& SSD-E3\Official{} \DraftSize{32}
& \ResultPair{1.42}{2.01}
& \ResultPair{1.40}{1.91}
& \ResultPair{1.38}{1.90}
& \ResultPair{1.44}{2.00}
& \ResultPair{1.39}{1.88}
& \ResultPair{1.47}{2.04}
& \ResultPair{1.44}{1.93}
& \ResultPair{1.42}{1.95} \\

& DFlash\Official{} \DraftSize{16}
& \ResultPair{4.39}{6.19}
& \ResultPair{5.76}{7.84}
& \ResultPair{5.27}{7.10}
& \SecondS{4.76}{6.49}
& \ResultPair{4.28}{5.70}
& \ResultPair{5.32}{7.09}
& \ResultPair{2.50}{3.35}
& \ResultPair{4.61}{6.25} \\

& DFlash \DraftSize{32}
& \ResultPair{5.42}{8.35}
& \ResultPair{5.09}{7.68}
& \ResultPair{4.21}{6.40}
& \ResultPair{3.92}{5.97}
& \ResultPair{3.57}{5.38}
& \ResultPair{4.22}{6.27}
& \ResultPair{2.33}{3.48}
& \ResultPair{4.11}{6.22} \\

& Domino\Official{} \DraftSize{16}
& \SecondPair{5.71}{9.09}
& \SecondA{5.37}{8.48}
& \ResultPair{4.55}{7.18}
& \ResultPair{4.28}{6.87}
& \SecondA{4.11}{6.42}
& \ResultPair{4.49}{7.06}
& \SecondPair{2.52}{3.95}
& \ResultPair{4.43}{7.01} \\

& DFlare\Official{} \DraftSize{16}
& \ResultPair{5.08}{7.62}
& \SecondBest{6.10}{8.96}
& \BestPair{5.56}{8.08}
& \BestA{4.74}{7.01}
& \SecondBest{4.55}{6.53}
& \SecondBest{5.56}{8.06}
& \BestPair{2.87}{4.14}
& \SecondBest{4.92}{7.20} \\

& DStream \DraftSize{32}
& \BestPair{6.91}{9.80}
& \BestPair{6.46}{8.96}
& \SecondPair{5.44}{7.37}
& \BestSecond{5.10}{6.92}
& \BestS{4.74}{6.17}
& \BestSecond{5.59}{7.35}
& \BestS{2.87}{3.73}
& \BestSecond{5.30}{7.19} \\

\midrule


\multirow{7}{*}{Qwen3-8B}
& EAGLE-3\Official{} \DraftSize{60}
& \ResultPair{2.08}{3.74}
& \ResultPair{2.08}{3.57}
& \ResultPair{2.00}{3.60}
& \ResultPair{2.09}{3.71}
& \ResultPair{1.88}{3.34}
& \ResultPair{1.87}{3.48}
& \ResultPair{2.05}{3.25}
& \ResultPair{2.01}{3.53} \\

& SSD-E3\Official{} \DraftSize{32}
& \ResultPair{1.52}{2.06}
& \ResultPair{1.55}{1.98}
& \ResultPair{1.48}{1.97}
& \ResultPair{1.55}{2.07}
& \ResultPair{1.39}{1.90}
& \ResultPair{1.46}{2.04}
& \ResultPair{1.61}{1.91}
& \ResultPair{1.51}{1.99} \\

& DFlash\Official{} \DraftSize{16}
& \ResultPair{4.51}{6.22}
& \ResultPair{6.14}{7.99}
& \SecondS{5.32}{7.17}
& \SecondS{4.73}{6.41}
& \SecondS{4.16}{5.66}
& \ResultPair{5.12}{7.15}
& \ResultPair{2.75}{3.31}
& \ResultPair{4.68}{6.27} \\

& DFlash \DraftSize{32}
& \SecondS{6.05}{8.70}
& \ResultPair{6.06}{8.26}
& \ResultPair{4.29}{6.20}
& \ResultPair{4.59}{6.45}
& \ResultPair{3.86}{5.58}
& \ResultPair{4.53}{6.61}
& \ResultPair{2.85}{3.58}
& \ResultPair{4.60}{6.48} \\

& Domino\Official{} \DraftSize{16}
& \SecondA{5.95}{9.36}
& \ResultPair{5.93}{8.85}
& \SecondA{4.95}{7.64}
& \SecondA{4.65}{7.20}
& \BestA{4.15}{6.48}
& \ResultPair{4.60}{7.30}
& \SecondA{2.94}{3.99}
& \SecondA{4.74}{7.26} \\

& DFlare\Official{} \DraftSize{16}
& \ResultPair{4.84}{7.58}
& \SecondPair{6.20}{9.08}
& \BestPair{5.39}{8.18}
& \ResultPair{4.64}{7.01}
& \SecondS{4.16}{6.38}
& \SecondBest{5.22}{8.08}
& \SecondBest{3.07}{4.06}
& \SecondS{4.79}{7.20} \\

& DStream \DraftSize{32}
& \BestPair{7.46}{10.36}
& \BestPair{7.47}{9.80}
& \ResultPair{5.16}{7.19}
& \BestPair{5.65}{7.66}
& \BestSecond{4.62}{6.39}
& \BestSecond{5.45}{7.71}
& \BestS{3.09}{3.86}
& \BestPair{5.56}{7.57} \\

\midrule
\TempRow{1}
\midrule


\multirow{7}{*}{Qwen3-4B}
& EAGLE-3\Official{} \DraftSize{60}
& \ResultPair{1.85}{3.71}
& \ResultPair{1.72}{3.37}
& \ResultPair{1.58}{3.21}
& \ResultPair{1.75}{3.44}
& \ResultPair{1.72}{3.36}
& \ResultPair{1.52}{3.10}
& \ResultPair{1.66}{3.29}
& \ResultPair{1.69}{3.35} \\

& SSD-E3\Official{} \DraftSize{32}
& \ResultPair{1.24}{1.80}
& \ResultPair{1.19}{1.69}
& \ResultPair{1.14}{1.68}
& \ResultPair{1.26}{1.79}
& \ResultPair{1.19}{1.69}
& \ResultPair{1.13}{1.65}
& \ResultPair{1.20}{1.70}
& \ResultPair{1.19}{1.72} \\

& DFlash\Official{} \DraftSize{16}
& \ResultPair{3.63}{5.30}
& \ResultPair{4.22}{5.91}
& \SecondS{3.26}{4.66}
& \ResultPair{3.84}{5.48}
& \ResultPair{3.35}{4.78}
& \SecondS{3.47}{4.97}
& \ResultPair{2.02}{2.84}
& \ResultPair{3.40}{4.85} \\

& DFlash \DraftSize{32}
& \ResultPair{4.43}{6.95}
& \ResultPair{3.76}{5.67}
& \ResultPair{2.66}{4.14}
& \ResultPair{3.38}{5.20}
& \ResultPair{3.00}{4.58}
& \ResultPair{2.84}{4.40}
& \ResultPair{2.00}{3.05}
& \ResultPair{3.15}{4.86} \\

& Domino\Official{} \DraftSize{16}
& \SecondBest{4.52}{8.17}
& \BestA{3.77}{6.54}
& \BestA{3.04}{5.39}
& \SecondA{3.44}{6.13}
& \SecondA{3.14}{5.52}
& \ResultPair{2.88}{5.04}
& \BestA{2.05}{3.49}
& \BestA{3.26}{5.75} \\

& DFlare\Official{} \DraftSize{16}
& \ResultPair{4.17}{6.57}
& \SecondPair{4.24}{6.44}
& \ResultPair{3.20}{4.98}
& \SecondS{3.86}{6.03}
& \SecondBest{3.55}{5.53}
& \BestPair{3.53}{5.63}
& \SecondPair{2.19}{3.47}
& \SecondS{3.54}{5.52} \\

& DStream \DraftSize{32}
& \BestSecond{5.63}{8.07}
& \BestPair{4.58}{6.54}
& \BestSecond{3.50}{5.05}
& \BestPair{4.58}{6.22}
& \BestS{3.87}{5.43}
& \BestSecond{3.53}{5.09}
& \BestS{2.33}{3.40}
& \BestSecond{4.00}{5.68} \\

\midrule


\multirow{7}{*}{Qwen3-8B}
& EAGLE-3\Official{} \DraftSize{60}
& \ResultPair{1.99}{3.61}
& \ResultPair{1.81}{3.32}
& \ResultPair{1.69}{3.15}
& \ResultPair{1.88}{3.54}
& \ResultPair{1.70}{3.25}
& \ResultPair{1.70}{2.89}
& \ResultPair{1.54}{2.99}
& \ResultPair{1.76}{3.25} \\

& SSD-E3\Official{} \DraftSize{32}
& \ResultPair{1.38}{1.85}
& \ResultPair{1.28}{1.73}
& \ResultPair{1.22}{1.67}
& \ResultPair{1.33}{1.86}
& \ResultPair{1.19}{1.69}
& \ResultPair{1.28}{1.61}
& \ResultPair{1.18}{1.68}
& \ResultPair{1.27}{1.73} \\

& DFlash\Official{} \DraftSize{16}
& \ResultPair{3.79}{5.17}
& \ResultPair{4.17}{5.67}
& \SecondS{3.47}{4.70}
& \ResultPair{3.66}{5.15}
& \ResultPair{3.17}{4.58}
& \ResultPair{3.91}{4.98}
& \ResultPair{1.93}{2.79}
& \ResultPair{3.44}{4.72} \\

& DFlash \DraftSize{32}
& \ResultPair{4.86}{6.94}
& \ResultPair{4.14}{5.84}
& \ResultPair{3.02}{4.36}
& \ResultPair{3.63}{5.41}
& \ResultPair{3.13}{4.72}
& \ResultPair{3.76}{4.97}
& \ResultPair{2.03}{3.05}
& \ResultPair{3.51}{5.04} \\

& Domino\Official{} \DraftSize{16}
& \SecondPair{4.92}{7.95}
& \SecondA{4.15}{6.65}
& \BestA{3.37}{5.38}
& \SecondA{3.74}{6.23}
& \BestA{3.29}{5.58}
& \ResultPair{3.69}{5.52}
& \BestA{2.07}{3.57}
& \SecondA{3.61}{5.84} \\

& DFlare\Official{} \DraftSize{16}
& \ResultPair{4.32}{6.52}
& \SecondS{4.22}{6.26}
& \ResultPair{3.38}{5.03}
& \SecondS{3.75}{5.75}
& \SecondS{3.42}{5.35}
& \BestPair{4.35}{5.93}
& \SecondPair{2.25}{3.46}
& \SecondS{3.67}{5.47} \\

& DStream \DraftSize{32}
& \BestPair{5.89}{8.26}
& \BestPair{4.88}{6.90}
& \BestSecond{3.63}{5.23}
& \BestPair{4.29}{6.25}
& \BestSecond{3.68}{5.44}
& \SecondPair{4.33}{5.72}
& \BestS{2.26}{3.40}
& \BestPair{4.14}{5.89} \\

\bottomrule
\end{tabular}%
}
\end{table*}

\subsection{Analysis}

\begin{figure}[!t]
    \centering
    \includegraphics[width=\columnwidth]{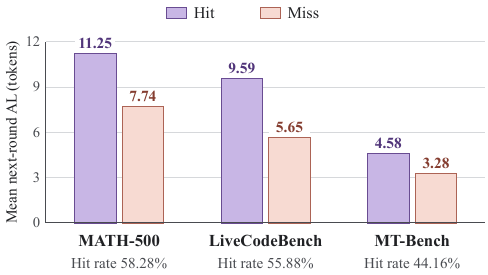}
    \caption{Mean acceptance length (AL) in round $t+1$ grouped
    by the branch outcome in round $t$ for Qwen3-8B with three
    branches under greedy decoding. After a hit, we reuse the
    refined draft. After a miss, we generate a fresh draft in
    one masked pass.}
    \label{fig:branch_hit}
    \vspace{-8pt}
\end{figure}

\begin{figure}[!t]
    \centering
    \includegraphics[width=\columnwidth]
    {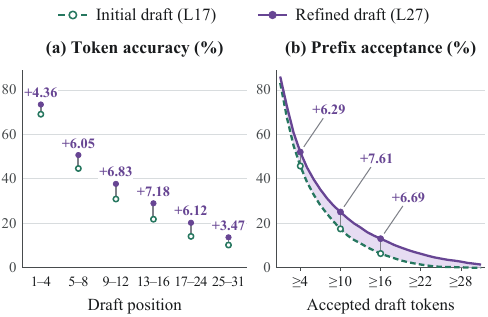}
    \caption{Draft refinement on AIME25 with Qwen3-8B under greedy
    decoding. (a) Token accuracy by draft position, including
    predictions after the first mismatch. (b) Probability of
    accepting at least $k$ draft tokens ($K\geq k$), excluding
    the bonus token. Labels show absolute gains in percentage
    points, computed before rounding. Panel (b) highlights
    $k\in\{4,10,16\}$.}
    \label{fig:draft_refinement}
    \vspace{-8pt}
\end{figure}

\noindent\textbf{Branch hits and next-round acceptance length.}
A branch hit allows DStream to reuse a refined draft,
potentially benefiting both round latency and subsequent
acceptance length (AL).
As shown in Figure~\ref{fig:branch_hit}, mean next-round
AL is consistently higher after a hit than after a miss
across all three benchmarks.
Interestingly, similar hit rates can correspond to
different relative gains in acceptance length.
MATH-500 and LiveCodeBench exhibit comparable hit rates
(58.28\% and 55.88\%), yet mean next-round AL is
45.3\% higher after a hit on MATH-500 and 69.7\%
higher on LiveCodeBench.
This suggests that the benefit of branch prediction
depends on both how often a refined draft can be reused
and how much it improves subsequent acceptance.
However, contexts in which verification outcomes are
easier to predict may also admit longer continuations.
We therefore isolate the effect of refinement through
paired comparisons on identical decoding contexts
in Figure~\ref{fig:draft_refinement}.

\begin{figure}[!t]
    \centering
    \includegraphics[width=\columnwidth]{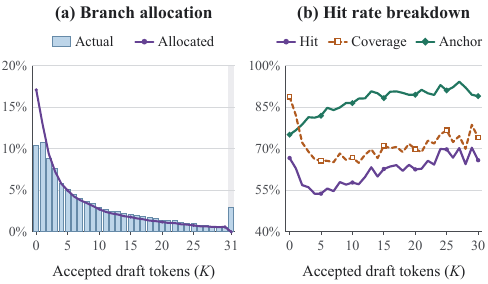}
    \caption{Branch prediction on MATH-500 with Qwen3-8B.
(a) Observed acceptance positions and branch allocation.
Shading indicates full acceptance ($K=31$).
(b) Branch hit rate, position coverage, and conditional
anchor accuracy by $K$.}
    \label{fig:branch_positions}
    \vspace{-10pt}
\end{figure}

\noindent\textbf{Branch allocation and anchor accuracy.}
DStream allocates more branches to early acceptance
boundaries, reflecting the concentration of verification
outcomes at shorter prefixes
(Figure~\ref{fig:branch_positions}(a)).
Interestingly, although the last seven eligible
boundaries ($24\leq K\leq30$) receive only 4.8\%
of all branches, their hit rate exceeds that of
the first eight boundaries ($0\leq K\leq7$)
by 9.56 percentage points.
To understand this difference, we decompose branch
prediction into boundary coverage and conditional
anchor accuracy (Figure~\ref{fig:branch_positions}(b)).
Boundary coverage remains nearly identical across
the two groups (74.44\% vs.\ 74.53\%), whereas
conditional anchor accuracy increases from 79.06\%
to 91.79\%.
The higher hit rate at longer prefixes therefore
arises primarily from more accurate anchor predictions.
This highlights the importance of anticipating the
next anchor alongside the acceptance boundary when
preparing candidate continuations.

\begin{figure}[!b]
    \centering
    \includegraphics[width=\columnwidth]{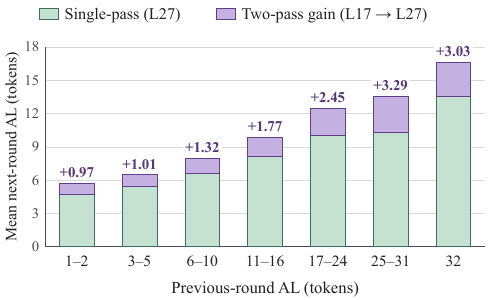}
    \caption{Mean acceptance length (AL) in round $t+1$
grouped by AL in round $t$ on AIME25 with Qwen3-8B
under greedy decoding. Both axes include the bonus
token. Green shows single-pass AL (L27), and purple
shows the gain from two-pass drafting
(L17$\rightarrow$L27). For full acceptance
($\mathrm{AL}=32$), we obtain the two-pass result
by replay.}
    \label{fig:refinement_gain}
\end{figure}

\noindent\textbf{Acceptance length across consecutive rounds.}
We examine whether the benefit of refinement varies
with the acceptance length of the preceding round.
Across 7{,}507 pairs of consecutive rounds from all
30 AIME25 problems, longer accepted prefixes tend
to be followed by longer ones under both drafting
strategies (Figure~\ref{fig:refinement_gain}).
This suggests that the predictability of the target
continuation persists across consecutive rounds.
Interestingly, the advantage of two-pass drafting
grows even as the single-pass baseline improves.
The average gain increases from 0.97 tokens following
rounds with an AL of 1--2 to 3.29 tokens following
rounds with an AL of 25--31.
Both strategies have access to the same layer-27
target features and are evaluated on identical
decoding contexts.
The widening gap suggests that generating an initial
draft early provides useful token-level context for
subsequent refinement, particularly when the target
continuation is already relatively predictable.

\begin{table}[!b]
\centering
\caption{Comparison of hidden state fusion strategies
on MATH-500 with Qwen3-8B.
All draft models are trained on 80K samples for
six epochs using the same seven target layers.
Parameters and latency refer to the fusion module only.
$\tau_1$ and $\tau_2$ denote the average acceptance
lengths of the first and second passes evaluated
on identical decoding contexts, respectively,
with $\Delta\tau=\tau_2-\tau_1$.}
\label{tab:fusion}
\small
\setlength{\tabcolsep}{2pt}
\begin{tabular*}{\columnwidth}
{@{\extracolsep{\fill}}lccccc@{}}
\toprule
Fusion Strategy & Params. & Latency
& $\tau_1$ & $\tau_2$ & $\Delta\tau$ \\
\midrule
GRU
& 100.8M & 1.160 ms
& 4.265 & 5.233 & +0.968 \\
Attention
& \textbf{67.3M} & 0.673 ms
& 4.310 & 5.269 & +0.959 \\
Incremental Sum
& 117.4M & \textbf{0.448 ms}
& \textbf{4.459} & \textbf{5.436}
& \textbf{+0.977} \\
\bottomrule
\end{tabular*}
\end{table}

\noindent\textbf{Token accuracy and prefix acceptance.}
We compare the initial and refined drafts against
the same greedy continuation in 7{,}429 paired
contexts, excluding transitions after full acceptance
and replaying both passes with the verified anchor
on branch misses.
Figure~\ref{fig:draft_refinement}(a) evaluates each
token independently of earlier prediction errors.
Refinement improves accuracy throughout the block,
raising it from 12.72\% to 17.75\% across positions
16--31, suggesting that the initial draft provides
useful context for predicting distant tokens.
In contrast, Figure~\ref{fig:draft_refinement}(b)
measures the probability that the first $k$ draft
tokens all match the target continuation.
Under this prefix constraint, correcting an early
error can recover multiple subsequent predictions.
Indeed, 32.6\% of the additional accepted tokens
in rounds with longer refined prefixes were already
correct in the initial draft.
Refinement more than doubles the probability of
accepting at least 16 draft tokens, from 6.37\%
to 13.06\%.
Although long prefixes remain relatively rare,
summing the acceptance probability gains across
positions 16--31 shows that they account for
40.4\% of the increase in mean AL from 5.96
to 7.61 tokens.

\begin{figure}[!t]
    \centering
    \includegraphics[width=\columnwidth,
    trim={0pt 65pt 0pt 60pt},
    clip]{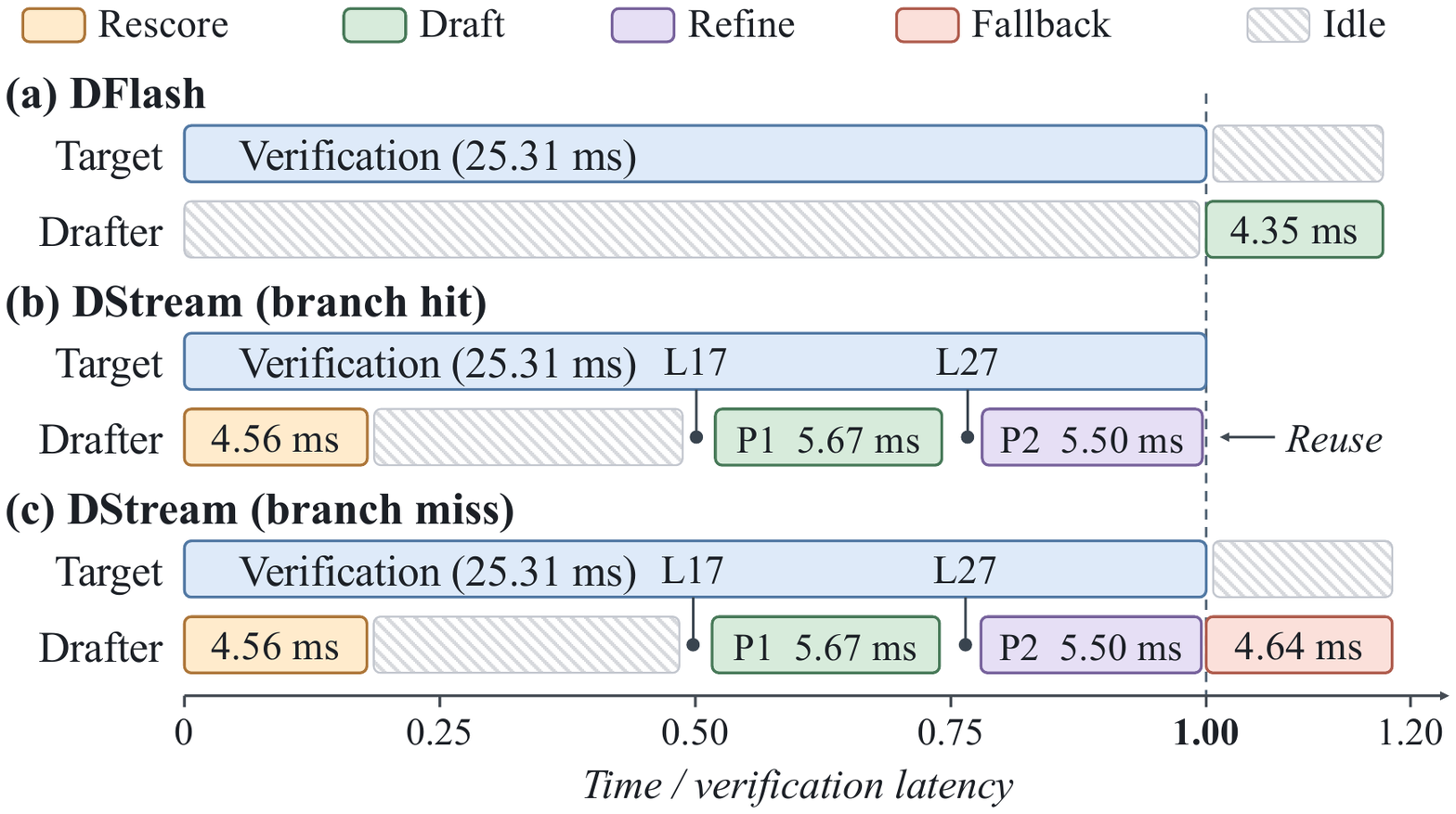}
    \caption{Per-round latency breakdown on MATH-500 with
Qwen3-8B under greedy decoding. Both methods use a block
size of 32. P1 and P2 denote the first and second drafting
passes, respectively. L17 and L27 indicate when intermediate
target features become available. Rescoring and both drafting
passes overlap with target verification, while fallback
drafting is performed only on branch misses. Labels show
mean stage durations in milliseconds across applicable rounds.}
    \label{fig:latency_breakdown}
\end{figure}

\noindent\textbf{Per-round latency.}
Figure~\ref{fig:latency_breakdown} illustrates how DStream
overlaps draft generation with target verification.
In DFlash, the drafter remains idle throughout verification
and subsequently requires 4.35\,ms to generate the next
draft. DStream exploits this idle period by first rescoring
the submitted draft during the early target layers.
As intermediate features become available at L17, the
drafter generates an initial continuation, which it
subsequently refines using deeper features from L27.
This schedule hides nearly all of the drafting and
refinement latency within the verification window.
On a branch hit, the refined draft can be reused
immediately, eliminating the post-verification drafting
pass. On a miss, fallback drafting takes 4.64\,ms,
comparable to the drafting cost already incurred by DFlash.
This asymmetry allows DStream to benefit from branch hits
while incurring only a modest latency penalty on misses,
reducing mean round latency by 4.5\% overall.

\subsection{Ablations of the Drafting Design}
\label{sec:drafting-ablations}

\noindent\textbf{Hidden-state fusion.}
Table~\ref{tab:fusion} shows that the choice of fusion
strategy primarily affects the quality of the initial draft.
The advantage of Incremental Sum over Attention is already
0.15 tokens after the first pass and grows to just 0.17
tokens after refinement.
Across all three strategies, the second pass adds
0.96--0.98 tokens on average, suggesting that the benefit
of refinement is robust to the choice of fusion module.
As deeper features arrive, Incremental Sum reuses the
accumulated projections from the first pass
and adds only the contributions from newly available layers.
Despite having the most parameters, it achieves
the lowest fusion latency and the highest mean AL
in both passes.

\begin{table}[t]
\centering
\caption{Effect of branch budget on AIME25 with Qwen3-8B under greedy decoding. Overrun rate is the fraction of rounds where drafting ends after verification, accounting for clock alignment uncertainty. Mean overrun is averaged over all rounds.}
\label{tab:branch_budget}
\small
\setlength{\tabcolsep}{4pt}
\renewcommand{\arraystretch}{1.1}
\resizebox{\columnwidth}{!}{%
\begin{tabular}{@{}cccccc@{}}
\toprule
Branches & Speedup & $\tau$ & Hit Rate
& Overrun Rate & Mean Overrun \\
\midrule
2 & 5.27$\times$ & 7.11 & 44.23\%
  & \textbf{5.97\%} & \textbf{0.04 ms} \\
3 & \textbf{5.31}$\boldsymbol{\times}$ & 7.19 & 52.96\%
  & 71.08\% & 0.30 ms \\
4 & 5.20$\times$ & 7.23 & 58.93\%
  & 98.71\% & 1.33 ms \\
5 & 4.88$\times$ & \textbf{7.27} & \textbf{63.42\%}
  & 99.84\% & 3.66 ms \\
\bottomrule
\end{tabular}%
}
\end{table}

\noindent\textbf{Effect of branch budget.} Preparing more branches makes a fallback less likely,
but it also increases the time needed to prepare each
batch of candidates (Table~\ref{tab:branch_budget}).
With three branches, drafting finishes after verification in
71.08\% of rounds, yet the mean overrun across all rounds
is only 0.30\,ms. This configuration achieves the highest
measured speedup on AIME25, slightly ahead of two
branches despite more frequent overruns.
Increasing the budget from three to five raises the hit
rate by 10.46 percentage points but adds only 0.08 tokens
per round and increases mean overrun to 3.66\,ms.
The extra hits no longer offset the longer wait.
We therefore use three branches for Qwen3-8B.

\begin{table}[!t]
\centering
\caption{Ablation of draft rescoring on Qwen3-8B under greedy decoding, averaged over seven benchmarks. $H$ and $M$ denote branch hits and misses, respectively. Conditional hit rates depend on the previous branch outcome.}
\label{tab:probability_refinement}
\small
\setlength{\tabcolsep}{3pt}
\renewcommand{\arraystretch}{1.1}
\resizebox{\columnwidth}{!}{%
\begin{tabular}{@{}lccccc@{}}
\toprule
Refinement
& $P(H \mid H)$
& $P(H \mid M)$
& Hit Rate
& $\tau$
& Speedup \\
\midrule
None
& 43.11
& 45.36
& 44.55
& 7.43
& 5.28$\times$ \\

Miss Only
& 43.25
& 57.32
& 50.23
& 7.51
& 5.39$\times$ \\

All (1 iter.)
& \textbf{50.70}
& \textbf{59.55}
& \textbf{54.62}
& \textbf{7.57}
& \textbf{5.56}$\boldsymbol{\times}$ \\

All (2 iter.)
& 50.56
& 59.30
& 54.45
& 7.56
& 5.47$\times$ \\
\bottomrule
\end{tabular}%
}
\end{table}

\noindent\textbf{Effect of draft rescoring.} After a miss, the drafter predicts all fallback tokens
from masks, without seeing the tokens proposed at other
positions. Rescoring lets it use the completed draft to
rank boundary--anchor pairs.
As shown in Table~\ref{tab:probability_refinement},
rescoring only after misses raises $P(H\mid M)$ from
45.36\% to 57.32\%, while $P(H\mid H)$ changes little.
Even after a hit, the reused draft can differ from the
initial predictions used as input to the refinement pass.
Extending rescoring to hits raises $P(H\mid H)$ from
43.25\% to 50.70\%. A second rescoring pass yields no
further improvement in hit rate or acceptance length and
reduces mean speedup. DStream therefore rescores each
submitted draft once.

\section{Conclusion}

We introduced DStream, which exploits progressively
available target features to generate and refine candidate
drafts during verification. Refinement improves token accuracy
throughout the draft block and enables the acceptance of
previously correct tokens by resolving earlier errors.
Across seven benchmarks, DStream consistently improves
acceptance length and decoding speed over DFlash at the same
block size, achieving mean speedups over autoregressive decoding
of $5.30\times$ and $5.56\times$ on Qwen3-4B and Qwen3-8B,
respectively, under greedy decoding.

\bibliography{icml2027}
\bibliographystyle{icml2027}

\end{document}